\pdfoutput=1
\documentclass[conference]{IEEEtran}
\ifdefined\XeTeXrevision\usepackage[OT1]{fontenc}\fi
\usepackage{times}

\usepackage[numbers]{natbib}
\usepackage{xcolor}
\definecolor{linkblue}{rgb}{0.0,0.28,0.62}
\usepackage[bookmarks=true,colorlinks=true,citecolor=linkblue,linkcolor=linkblue,urlcolor=linkblue]{hyperref}
\usepackage{amsmath,amssymb}
\usepackage{graphicx}
\usepackage{capt-of}
\usepackage{stfloats}
\usepackage{booktabs}
\usepackage{array}
\newcolumntype{L}[1]{>{\raggedright\arraybackslash}p{#1}}

\ifdefined
\fi
\hypersetup{pdftitle={CoMaR: Collecting Contact Map Representation for Cross-Embodiment Dexterous Manipulation},
  pdfauthor={Jia Zuo, Tianhao Long, Yuyang Cai, Shiqi Pan, Junyi Chen, Jitong Li, Bo Huang, Jiazheng Liao, Meiqiang Shi, Zhengpeng Zhai, Wenjun Chen, Wensheng Wang, Chuanyu Li, Shuyi Wu, Wenguang Wang},
  pdfsubject={Robot learning from human demonstrations},
  pdfkeywords={dexterous manipulation; tactile sensing; retargeting; human demonstrations}}

\begin{document}

\title{CoMaR: Collecting Contact Map Representation for Cross-Embodiment Dexterous Manipulation}

\author{%
  \IEEEauthorblockN{%
    Jia~Zuo$^{*\dagger}$, Tianhao~Long$^{*}$, Yuyang~Cai$^{*}$, Shiqi~Pan$^{*}$, Junyi~Chen,\\
    Jitong~Li, Bo~Huang, Jiazheng~Liao, Meiqiang~Shi, Zhengpeng~Zhai,\\
    Wenjun~Chen, Wensheng~Wang, Chuanyu~Li, Shuyi~Wu, Wenguang~Wang%
  }%
  \IEEEauthorblockA{%
    BrainCo\\
    \footnotesize $^{*}$Equal contribution.\quad $^{\dagger}$Corresponding author.\\[2pt]
    \footnotesize Project Page: \href{https://braincotech.github.io/brainco-revohuman-sdk/\#report-tldr}{\texttt{braincotech.github.io/brainco-revohuman-sdk/\#report-tldr}}\\
    \footnotesize Dataset: \href{https://huggingface.co/datasets/BrainCoTech/BrainCo-CoMaR-RevoHuman}{\texttt{hf.co/datasets/BrainCoTech/BrainCo-CoMaR-RevoHuman}}%
  }%
}

\makeatletter
\g@addto@macro\@maketitle{\vspace{-6pt}{\centering
\setcounter{figure}{0}%
\includegraphics[width=\textwidth]{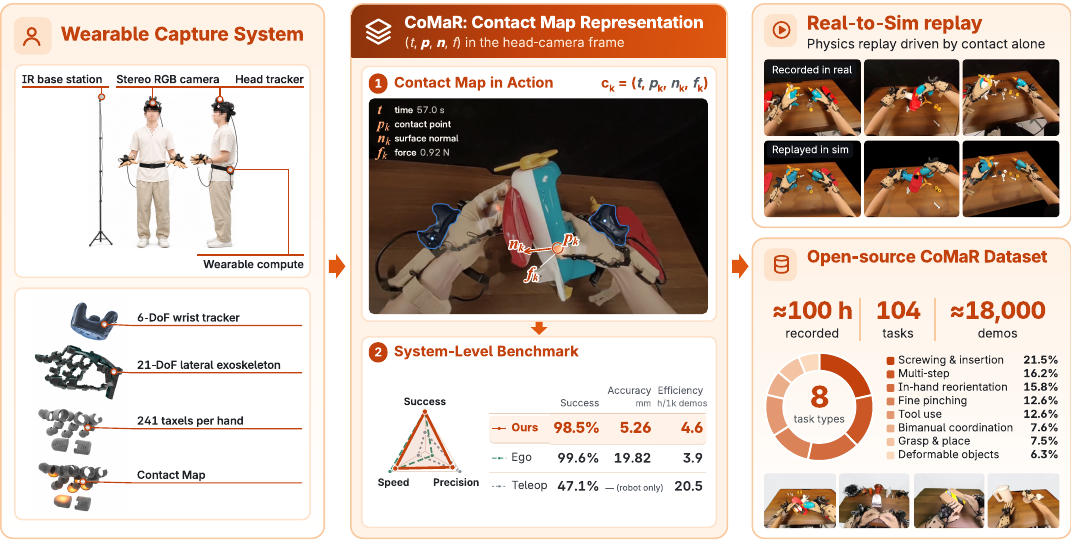}\par
\begin{minipage}{\textwidth}
\captionof{figure}{Overview. \textbf{Left:} wearable capture system. \textbf{Center:} CoMaR $(t, \mathbf{p}_k, \mathbf{n}_k, f_k)$ in the head-camera frame, benchmarked against egocentric video and teleoperation. \textbf{Right:} contact-driven Real-to-Sim replay and the open-source CoMaR dataset.}
\label{fig:teaser}
\end{minipage}\par
}
\vspace{-9pt}}
\makeatother

\maketitle

\begin{abstract}
Morphological differences across human and robot hands break motion-centric transfer of dexterous demonstrations: copying joint angles misplaces contacts, while matching fingertips ignores the rest of the hand. Since hands act on objects only through surface contact, we introduce \textbf{CoMaR} (Contact Map Representation), a morphology-agnostic interface encoding timed 3D contact positions, normals, and forces $(t,\mathbf{p},\mathbf{n},f)$ in the head-camera frame. To capture CoMaR with high fidelity, broad capability, and high efficiency simultaneously, we build a wearable system rigidly mounting 241 full-finger taxels per hand onto a 21-joint lateral exoskeleton on a single clock. On a unified benchmark across these three axes, it achieves 5.26\,mm contact-point error (vs.\ 19.82\,mm for egocentric video), 98.5\% success over 75 tasks (vs.\ 99.6\% bare-hand), and 4.4$\times$ faster collection than teleoperation (4.6 vs.\ 20.5\,h per 1{,}000 successes). We open-source ${\approx}$100\,h of CoMaR data (104 tasks, ${\approx}$18{,}000 demonstrations), whose non-fingertip load (22\%/35\%) and grasp-side asymmetry inform future dexterous hand design.
\end{abstract}

\section{Introduction}
Over the past few years, embodied AI data collection has converged around four paradigms: teleoperation, handheld interfaces~\cite{cheng2026tacumi,chi2024umi}, physics-based real-to-sim-to-real (R2S2R) pipelines~\cite{han2026touchtwin}, and egocentric human video~\cite{hoque2026egodex,liu2025egozero,zheng2025wiyh}. Each modality has reshaped policy training. Teleoperation powers trajectory-aligned VLA models, and simulation drives R2S2R transfer. Egocentric video enables multi-stage pre-training with glove and teleoperation alignment, while UMI excels on parallel-jaw grippers. Yet rather than converging, the field keeps redesigning training pipelines to work around the limits of each data source. Stepping back, this raises a foundational question: \emph{what data does embodied dexterous manipulation truly need?}

In a data-driven era, human demonstrations are the most abundant source of manipulation data, which is why general-purpose robots adopt humanoid form. Yet even human hands vary in size and proportion. Robotic hands differ further in link lengths, joint spaces, DoF, and finger counts. This \emph{cross-embodiment gap} prevents data collected on one hand from transferring directly to another. Classical retargeting maps either joint angles~\cite{handa2020dexpilot} or fingertip keypoints~\cite{li2025maniptrans,liu2025dextrack,mandi2026dexmachina}. When finger lengths differ, neither works across the whole hand: copying joint angles misplaces the fingertips, while matching fingertips misplaces the rest of the finger. Yet humans rarely act through fingertips alone. We freely use the rest of the finger, finger sides, and even tools to complete the same task across different hand shapes. Thus, embodied manipulation needs data in a \emph{unified, morphology-agnostic representation}, rather than hand-specific kinematics or fingertip keypoints.

Classical mechanics identifies that representation: force, which a hand applies to an object only through \emph{contact}. Two kinematically different hands can induce the same object motion by reproducing the same contact wrench with different finger postures, making contact the natural cross-embodiment interface.

Although multiple paradigms have been explored to capture such contact-driven interactions, existing methods fail to combine \emph{high fidelity, high collection efficiency, and broad task capability}. Egocentric video lacks accurate contact localization and force sensing, while existing tactile gloves~\cite{song2025opentouch,sparklab2026humantouch,xu2025dexumi} omit spatial verification or cover only fingertips. Teleoperation is slow, limited in dexterity, and tied to one robot hand.

To realize contact as a cross-embodiment interface, we make three contributions (Fig.~\ref{fig:teaser}):
\begin{itemize}
\item \textbf{Unified Contact Map Representation (Sec.~\ref{sec:comar}):} We define the Contact Map Representation (CoMaR) in the head-camera frame, encoding timed 3D contact positions, surface normals, and normal forces independent of hand skeletons or object poses.
\item \textbf{Wearable Capture System and Evaluation (Sec.~\ref{sec:hardware}--\ref{sec:eval}):} We build a wearable system for efficient, high-fidelity, high-success CoMaR capture. It achieves 5.26\,mm mean contact-point position error (vs.\ 19.82\,mm for video), 98.5\% success on 75 tasks, and 1{,}000 successes in 4.6\,h, 4.4$\times$ faster than teleoperation.
\item \textbf{Open-Source ${\approx}$100\,h CoMaR Dataset (Sec.~\ref{sec:dataset}):} We release CoMaR data covering 104 household tasks across eight diverse manipulation families. Our analysis of whole-hand contact distributions informs future dexterous hand and capture-hardware design.
\end{itemize}

\section{Related Work}
\textbf{Dexterous data capture.}
Egocentric vision pipelines~\cite{hoque2026egodex,liu2025egozero,zheng2025wiyh} estimate hand pose from video but suffer self-occlusion at contact and lack force sensing. Robot-matched interfaces (UMI~\cite{chi2024umi}, TacUMI~\cite{cheng2026tacumi}, DexUMI~\cite{xu2025dexumi}) mirror a single end effector, binding data to that hand. Motion-capture gloves~\cite{li2025fsglove,tao2025dexwild,wang2024dexcap} omit touch, while tactile gloves~\cite{chen2026dexvitac,song2025opentouch,sparklab2026humantouch,sundaram2019stag,yin2026osmo} lack either full-finger kinematics or verified 3D taxel localization~\cite{song2025opentouch,sparklab2026humantouch}.

\textbf{Motion-centric retargeting.}
Kinematic methods (DexPilot~\cite{handa2020dexpilot}, dex-retargeting~\cite{qin2023anyteleop}) and neural geometric mappings (GeoRT~\cite{yin2025geort}) match joint angles or fingertip keypoints online but ignore contact physics. Physics-based RL methods~\cite{chen2024objdex,li2025maniptrans,liu2025dextrack,mandi2026dexmachina,pan2025spider} enforce simulation dynamics yet still track human keypoints or object trajectories, and---like grasp synthesis datasets~\cite{brahmbhatt2020contactpose,li2023gendexgrasp,taheri2020grab}---infer contact from meshes rather than real measurements.

\textbf{Contact-driven transfer.}
Prior contact-centric approaches map annotated contact regions geometrically~\cite{lakshmipathy2021contact}, anchor retargeting on simulated contacts~\cite{yang2026contact}, pair glove centroids with fingertip force loops (CARD~\cite{dai2026card}), align human and robot touch in latent space (TouchBridge~\cite{zhang2026touchbridge}, TactAlign~\cite{wi2026tactalign}, UniTacHand~\cite{zhang2025unitachand}), or study fingertip forces, wearable shifts, and real-to-sim touch~\cite{adeniji2025feel,han2026touchtwin,tian2026wearable}. None provide a spatially calibrated, full-finger contact representation for cross-embodiment transfer.

\section{CoMaR as a Unified Representation}
\label{sec:comar}

We define CoMaR as this unified cross-embodiment interface, pairing each tactile site's measurement with its 3D geometry. For each sensing site $k\in\{1,\dots,N\}$ at time $t$,
\begin{equation}
c_k(t) = \big(t,\ \mathbf{p}_k(t),\ \mathbf{n}_k(t),\ f_k(t)\big),
\label{eq:comar_def}
\end{equation}
where $\mathbf{p}_k\in\mathbb{R}^3$ is the site position, $\mathbf{n}_k\in\mathbb{S}^2$ is the outward unit normal of the sensing surface toward the object, and $f_k \ge 0$ is the normal tactile response (zero when the site is not in contact). The contact map $\mathcal{M}(t)=\{c_k(t)\}_{k=1}^{N}$ spans all $N$ sensing sites, with $f_k(t)=0$ outside the active contact set $\mathcal{S}(t)$ (Sec.~\ref{sec:eval_comp}).

\textbf{Kinematic measurement chain.}
For any articulated hand---whether human or robotic---with tactile sensing sites rigidly attached to its links, each site $k$ on link $L_j$ is mapped into a shared world frame $W$ via forward kinematics (FK):
\begin{equation}
{}^{W}\mathbf{p}_k(t) = {}^{W}T_{B}(t)\;{}^{B}T_{L_j}\big(\mathbf{q}(t)\big)\;{}^{L_j}\mathbf{p}_k,
\label{eq:chain}
\end{equation}
where ${}^{W}T_{B}(t)$ is the hand-base pose in the world frame (obtained from robot arm FK or an external wrist tracker), ${}^{B}T_{L_j}(\mathbf{q}(t))$ is the hand FK from base $B$ to link $L_j$ given joint angles $\mathbf{q}(t)$, and ${}^{L_j}\mathbf{p}_k$ is the site's fixed local coordinate on link $L_j$. The outward normal $\mathbf{n}_k(t)$ transforms through the same rotation chain.

\textbf{Unified head-camera frame.}
We express $\mathcal{M}(t)$ in the head-camera frame $c_t$ using the camera pose at $t$. Because contact is measured on the hand surface and localized through Eq.~\eqref{eq:chain} rather than defined in an object frame, $\mathcal{M}(t)$ requires no object pose and applies to arbitrary manipulated objects, including deformable ones. Since $c_t$ is tied to egocentric vision rather than any specific hand skeleton, a downstream policy can predict $\hat{\mathcal{M}}(t)$ directly from head RGB images, and any robot maps $c_t$ into its own base frame via head FK.
\section{A System for Efficient and High-Fidelity CoMaR Collection}
\label{sec:hardware}
Collecting CoMaR at scale requires rigidly anchoring every tactile site to a measured kinematic chain (Eq.~\eqref{eq:chain}) while keeping the glove thin and light enough to preserve bare-hand dexterity.

\textbf{Lateral exoskeleton and tactile-ring glove (Fig.~\ref{fig:teaser}, left).}
On each hand, a ${\approx}$5\,mm lateral exoskeleton runs along the side of each finger with 21 joint encoders, avoiding inertial drift and visual occlusion while leaving the palmar surface unobstructed. Each phalanx carries a wrap-around \emph{tactile ring} rigidly mounted to its exoskeleton link (14 rings, 241 taxels/hand), covering palmar and lateral surfaces and fixing each taxel's local pose ${}^{L_j}\mathbf{p}_k$ and normal on the kinematic chain. Because both encoders and tactile rings are rigidly mounted on the exoskeleton, the human hand acts solely as an actuator; hand-size differences across wearers do not alter the measured chain or introduce taxel localization error.

\textbf{Global tracking, vision, and single-clock acquisition (Table~\ref{tab:modality}).}
Three 6-DoF HTC Vive trackers (head and wrists) anchor both hands and the head in a shared world frame, giving ${}^{W}T_{B}(t)={}^{W}T_{H}(t)\,{}^{H}T_{B}$ via a fixed transform ${}^{H}T_{B}$. A wide-FOV global-shutter stereo head camera captures the bimanual workspace without rolling-shutter distortion and defines $c_t$, paired with two wrist cameras for close-up verification. All streams log on one untethered wearable compute unit under a single clock (Table~\ref{tab:modality}).

\begin{table}[t]
\centering
\caption{Data modalities and hardware specifications.}
\label{tab:modality}
\scriptsize
\setlength{\tabcolsep}{2.5pt}
\begin{tabular}{@{}L{1.20cm}L{3.75cm}L{0.95cm}L{2.20cm}@{}}
\toprule
Modality & Configuration & Rate & Role in CoMaR \\
\midrule
Joint angles & 21 encoders/hand (lateral exo.) & 200\,Hz & $\mathbf{q}(t)$ in Eq.~\eqref{eq:chain} \\
Tactile & 241 taxels/hand (14 rings, 0--20\,N, 0.01\,N) & ${\approx}$215\,Hz & $f_k(t)$ (palmar \& lat.) \\
Trackers & 3 6-DoF HTC Vive (head, L/R wrists) & 125\,Hz & ${}^{W}T_{H}(t)$, frame $c_t$ \\
Head cam. & Stereo $1920{\times}1200$ GS (190$^\circ{\times}$120$^\circ$ FOV) & 30\,fps & Defines $c_t$; policy \\
Wrist cam. & 2 RGB $640{\times}480$ (172$^\circ$ diag.\ FOV) & 30\,fps & Close-up check \\
\bottomrule
\end{tabular}
\end{table}
\section{Evaluating CoMaR Capture Performance}
\label{sec:eval}
\begin{figure*}[t]
\centering
\includegraphics[width=0.95\textwidth]{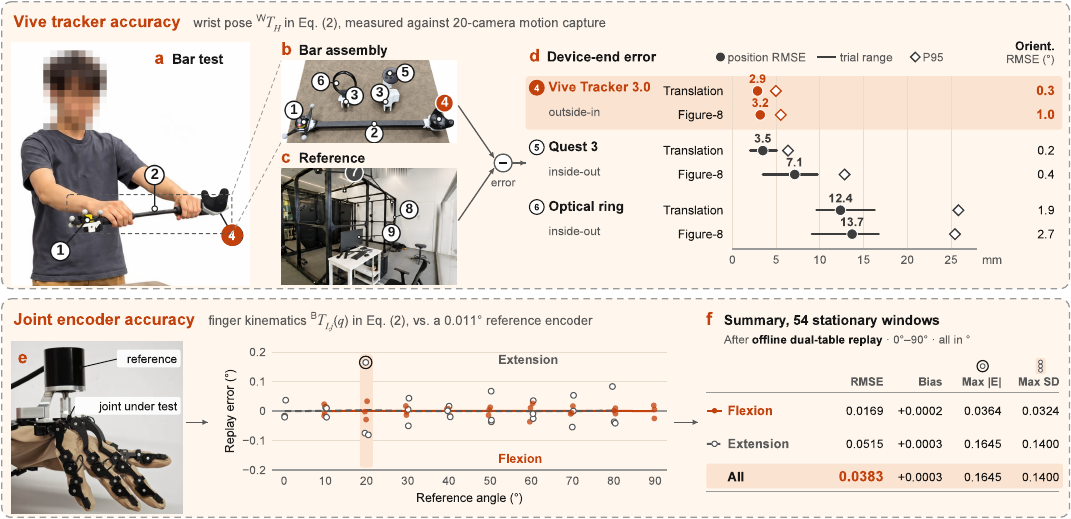}
\caption{Wrist tracker (a--d) and joint encoder (e,~f) accuracy. (a--c)~Bar test, device and mocap reference on a 500\,mm bar: \textbf{1}~marker cluster, \textbf{2}~bar, \textbf{3}~adapter, \textbf{4}~Vive Tracker 3.0, \textbf{5}~Quest 3, \textbf{6}~optical ring, \textbf{7}~mocap cameras, \textbf{8}~cage, \textbf{9}~workstation. (e)~Shading, hysteresis.}
\label{fig:tracker}
\end{figure*}

\begin{figure*}[t]
\centering
\includegraphics[width=0.98\textwidth]{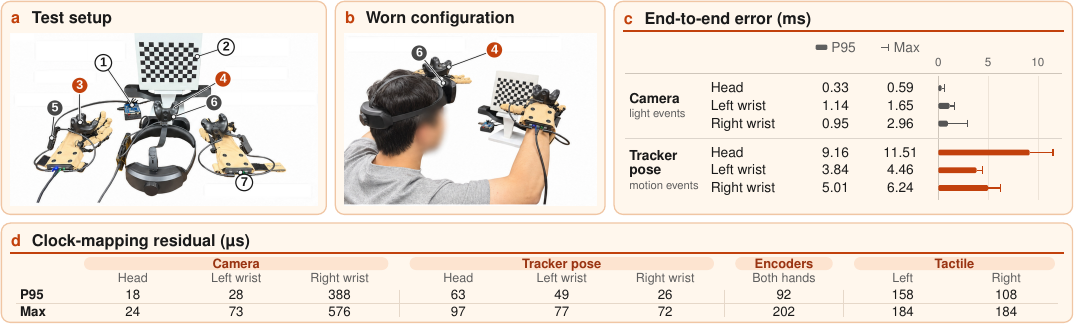}
\caption{Timestamp synchronization. (a)~Setup: \textbf{1}~LED board, \textbf{2}~checkerboard, \textbf{3}~wrist tracker, \textbf{4}~head tracker, \textbf{5}~wrist camera, \textbf{6}~head camera, \textbf{7}~glove controller. (b)~Worn. (c)~End-to-end error per stream (bar, P95; tick, max). (d)~Clock-mapping residual.}
\label{fig:sync}
\end{figure*}

We evaluate (1)~each sensing and alignment component placing a contact in space and time against an independent reference (Sec.~\ref{sec:eval_comp}), and (2)~whether the complete system surpasses egocentric video in contact fidelity while preserving near bare-hand capability and efficiency (Sec.~\ref{sec:eval_bench}).

\subsection{Component Accuracy, Timing, and Tactile Readout}
\label{sec:eval_comp}
\textbf{Wrist tracker (Fig.~\ref{fig:tracker}a--d).}
The wrist pose ${}^{W}T_{H}$ anchors every site, and the lever arm to the fingertips magnifies its orientation error. The Vive tracker, a Quest 3 controller, and an optical tracking ring each share a 500\,mm bar with a motion-capture reference body; in translation-dominant and rotation-rich trials the Vive tracker keeps millimeter-level position error and orientation error near or below one degree (Fig.~\ref{fig:tracker}d).

\textbf{Joint encoder (Fig.~\ref{fig:tracker}e,f).}
An angle error rotates every segment beyond the joint. One exoskeleton joint, coupled to a reference encoder (0.011$^\circ$ resolution), is stepped over 0--90$^\circ$ in 10$^\circ$ increments in both directions for three cycles (54 still windows); static RMSE stays within half a degree (Fig.~\ref{fig:tracker}f).

\textbf{Timestamp synchronization (Fig.~\ref{fig:sync}).}
A timing error becomes a position error while the hand moves. On the acquisition board's clock, a randomly pulsed LED times each camera's exposure, and the cameras time the trackers by matching tracker rotation to camera rotation solved from a checkerboard; encoder and tactile timestamps are the actual sampling instants, with their constant delay already removed. The clock-mapping residual about a linear fit against sample index is sub-millisecond for every stream (Fig.~\ref{fig:sync}d). After removing the constant part identified here, the trackers' larger end-to-end error, the offset from the true event time (Fig.~\ref{fig:sync}c), comes from the motion-dependent delay of their fused optical-inertial pose, not from their timestamps.

\begin{figure*}[b]
\centering
\begin{minipage}[t]{0.475\textwidth}
\centering
\includegraphics[width=\linewidth]{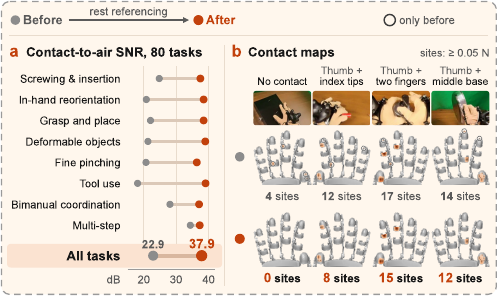}
\captionof{figure}{Rest referencing: SNR over 80 tasks (left) and contact maps before and after (right).}
\label{fig:tactile_pipe}
\end{minipage}\hfill
\begin{minipage}[t]{0.505\textwidth}
\centering
\includegraphics[width=\linewidth]{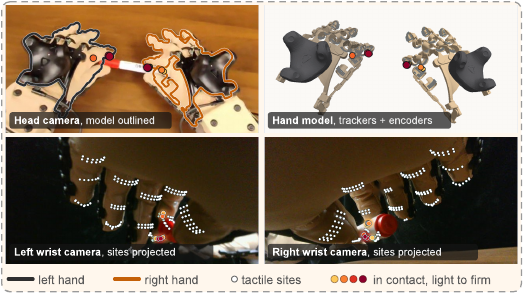}
\captionof{figure}{Data reprojection: hand model in the head camera, tactile sites in the wrist cameras.}
\label{fig:crosscheck}
\end{minipage}
\end{figure*}

\textbf{Tactile contact readout (Fig.~\ref{fig:tactile_pipe}).}
A site's rest reading varies between recordings, so sites are referenced offline to their own rest level, interpolated between still, contact-free windows at the start and end of each recording; a site enters $\mathcal{S}(t)$ at 0.05\,N. Over 80 tasks we compare the whole-hand contact-to-air SNR before and after referencing,
\begin{equation}
\mathrm{SNR}=10\log_{10}\frac{\sum_{t\in\mathcal{C}}R(t)^2/|\mathcal{C}|}{\sum_{t\in\mathcal{A}}R(t)^2/|\mathcal{A}|},
\label{eq:snr}
\end{equation}
where $R(t)=\sum_k r_k(t)$ sums one hand's 241 site readings (referenced sites zeroed below 0.05\,N), and contact frames $\mathcal{C}$ (any site ${\ge}\,0.05$\,N) and air frames $\mathcal{A}$ (all ${<}\,0.02$\,N, outside rest windows) are classified from raw readings of unreferenced sites and pooled per task, task type, or overall. Referencing raises the SNR on every task and changes contact amplitude by less than 2\%.

\textbf{Data reprojection (Fig.~\ref{fig:crosscheck}).}
A policy learns from camera images, so the posed hand must land where the cameras see it. With tracker and camera frames registered per recording, we project each wrist tracker into the head camera and compare it with its image position, found by matching its mesh silhouette to a segmentation, on still frames not used for the registration. Over recordings, the worse hand's median offset is 4.2\,px at the median and 7.3\,px at the 90th percentile in the 1920-pixel-wide fisheye head image (about 0.4$^\circ$ and 0.7$^\circ$).

\textbf{Real-to-Sim physics replay (Fig.~\ref{fig:teaser}, top right).}
As a physical check of capture accuracy beyond geometric projection, we replay recorded bimanual demonstrations in physics simulation using only the tracked wrist poses and glove joint angles, so the object moves solely through contact with the replayed hands. The replayed hands reliably lift and manipulate the object through contact alone, confirming that the recorded kinematics and contact geometry are physically consistent.

\subsection{System-Level Fidelity, Capability, and Efficiency}
\label{sec:eval_bench}
\begin{figure*}[t]
\centering
\begin{minipage}[t]{\columnwidth}
\centering
\includegraphics[width=\linewidth]{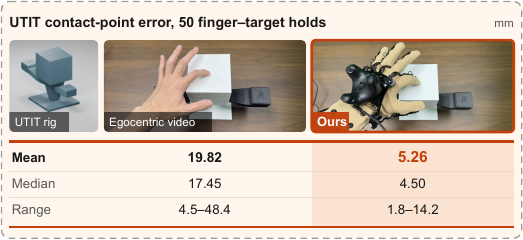}
\captionof{figure}{UTIT test: contact-point error over 50 holds under two conditions.}
\label{fig:utit}
\end{minipage}\hfill
\begin{minipage}[t]{\columnwidth}
\centering
\includegraphics[width=\linewidth]{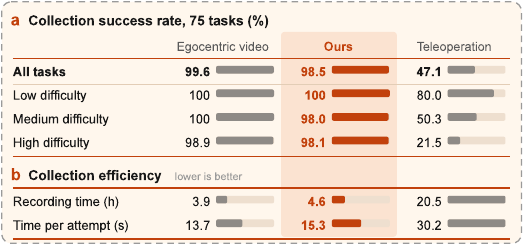}
\captionof{figure}{Collection over 75 tasks: (a)~success rate; (b)~hours per 1{,}000 successes and median attempt time.}
\label{fig:collect}
\end{minipage}
\vspace{-6pt}
\end{figure*}

Multiple paradigms can be used to collect a CoMaR dataset. To compare them systematically, we establish a unified benchmark along three dimensions---\emph{contact fidelity}, \emph{task capability}, and \emph{collection efficiency}---and evaluate the trade-offs among teleoperation (a dual-arm five-fingered robot), bare-hand egocentric video, and our wearable glove across two experiments (Figs.~\ref{fig:utit} and~\ref{fig:collect}).

\textbf{High fidelity: UTIT.}
The U Touch I Touch (UTIT) test evaluates contact-point position end to end via Eq.~\eqref{eq:chain}: each left-hand finger holds ten targets across two calibrated fixture surfaces (50 holds), scoring target-to-distal-surface distance against bare-hand egocentric video (26 joint poses and radii via SXR hand tracking, OpenXR \texttt{xrLocateHandJointsEXT}). Our glove localizes contacts far more accurately than egocentric video (Fig.~\ref{fig:utit}). Next, we will cover the fixture with a calibrated reference tactile layer to benchmark glove versus video-estimated force, and extend testing to middle, proximal, and lateral finger surfaces (Sec.~\ref{sec:dataset}).

\textbf{Capability range and efficiency: 75 tasks.}
To test whether our glove preserves bare-hand capability and speed, each of 75 household tasks (low, medium, and high difficulty) is attempted 10 times per condition, with unrecorded attempts counted as failures. Combining attempt time with success gives recording time per 1{,}000 successful demonstrations. Our system nearly matches bare-hand success and collects successful demonstrations 4.4$\times$ faster than teleoperation (Fig.~\ref{fig:collect}).

\begin{figure*}[b]
\vspace{-6pt}
\centering
\includegraphics[width=0.79\textwidth]{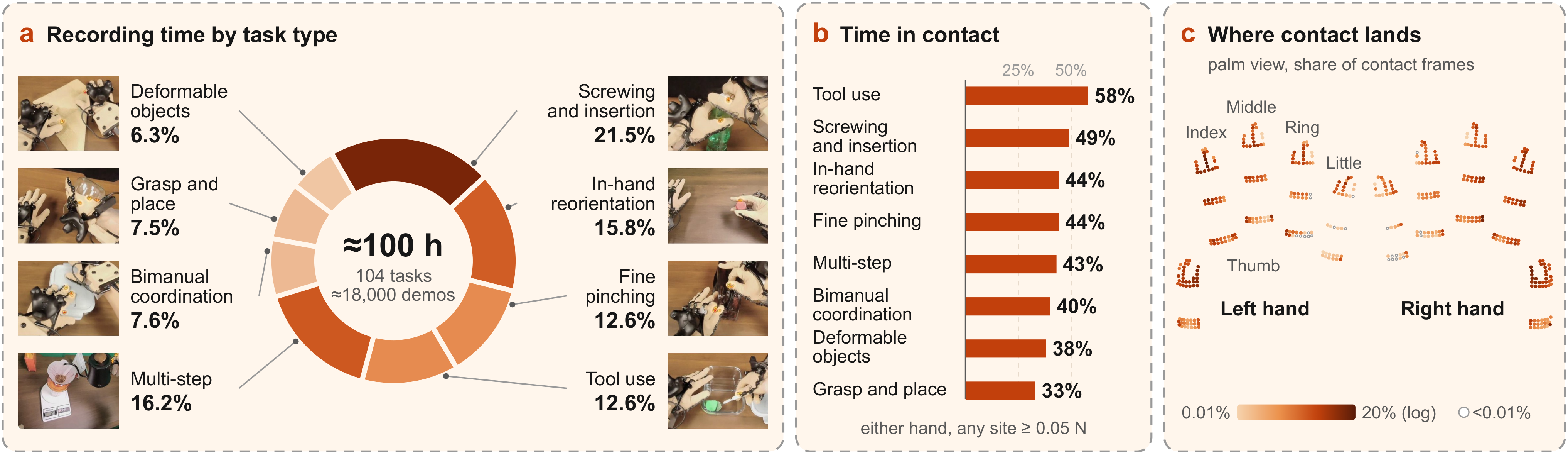}
\caption{Open-source CoMaR dataset: (a)~recording time by task type; (b)~time in contact by task type; (c)~contact locations (palm view).}
\label{fig:data_dist}
\end{figure*}

\section{Open-Source CoMaR Dataset}
\label{sec:dataset}
We open-source ${\approx}$100\,h of human demonstrations on \href{https://huggingface.co/datasets/BrainCoTech/BrainCo-CoMaR-RevoHuman}{HuggingFace} (see also our \href{https://braincotech.github.io/brainco-revohuman-sdk/\#report-tldr}{project page}): 104 household tasks of eight types and ${\approx}$18{,}000 demonstrations (Fig.~\ref{fig:data_dist}a). Each recording comes with its raw sensor streams (Table~\ref{tab:modality}) and its CoMaR maps. The release also includes the hand kinematic model with its calibration, and documentation of the coordinate frames. By duration, the 75 benchmark tasks, which also have egocentric-video and teleoperation recordings, make up 72\%. Across task types, at least one hand is in contact for 33\% (grasp and place) to 58\% (tool use) of the recorded time (Fig.~\ref{fig:data_dist}b).

\textbf{Spatial contact distribution on the hand (Fig.~\ref{fig:data_dist}c).}
Contact is not confined to the fingertips, which motivates full-hand, spatially resolved sensing. \textbf{22--35\%} of the tactile response falls on the middle and proximal phalanges; about \textbf{half} of contact frames involve two or more finger segments at once; in \textbf{over a third} of sustained fingertip contacts, the contact center shifts within the pad; and the sides of the fingers and thumb that face each other are touched \textbf{2--5$\times$} as often as their outer sides. Fingertip-only sensors therefore miss much of the load, single-taxel pads miss shifts within the pad, concurrent contacts need per-segment readout, and the exoskeleton is best placed on the outer side of each finger (Sec.~\ref{sec:hardware}).

\section{Discussion, Limitations, and Future Work}
\label{sec:discussion}
\textbf{Implications.}
CoMaR and our capture system treat measured surface contact as a morphology-agnostic interface, capturing calibrated full-finger contact at near bare-hand speed without binding data to one robot hand.

\textbf{Limitations.}
Our glove measures normal response only (excluding shear-driven tasks such as unscrewing caps), derives taxel poses from mounting geometry, leaves the palm uninstrumented, and currently evaluates UTIT on static fingertips only.

\textbf{Future work.}
Next, we will validate cross-embodiment transfer across distinct robot hands where kinematic replay fails, complete the planned UTIT force and full-finger extensions (Sec.~\ref{sec:eval_bench}), and use the CoMaR dataset to study how representing where forces act links recorded interaction to executable behavior across demonstrators, embodiments, objects, and contact conditions. These efforts will in turn guide the dataset's evolution toward broader contact coverage, validated force calibration, and more diverse demonstrations.

\clearpage
\bibliographystyle{plainnat}
\bibliography{references}

\end{document}